\documentclass[conference]{IEEEtran}
\usepackage{amsmath,amssymb,amsfonts}
\usepackage{booktabs,tabularx,cite,graphicx,xspace,tikz,microtype,url}
\usetikzlibrary{arrows.meta,positioning,fit,calc}
\newcolumntype{Y}{>{\raggedright\arraybackslash}X}
\newcommand{\method}{SCOPE\xspace}
\newcommand{\X}{\mathbf{X}}
\newcommand{\M}{\mathbf{M}}

\newcommand{\eps}{\boldsymbol{\epsilon}}
\newcommand{\R}{\mathbb{R}}
\newcommand{\Attn}{\operatorname{Attn}}
\newcommand{\Sfour}{\operatorname{S4}}
\newcommand{\FFill}{\operatorname{FFill}}
\newcommand{\BFill}{\operatorname{BFill}}
\newcommand{\Om}{\Omega_{\mathrm{mis}}}
\newcommand{\Oo}{\Omega_{\mathrm{obs}}}
\newcommand{\rstd}[2]{{#1}_{\pm #2}}
\newcommand{\dstd}[1]{{#1}_{\pm 0}}
\title{SCOPE: Decoupling Condition Scaffolds from Diffusion Targets for Probabilistic Traffic Imputation}
\author{
\IEEEauthorblockN{Xinjin Li\textsuperscript{1}, Tianxin Zhou\textsuperscript{2}, Yiliu Xu\textsuperscript{3}, Chengge Wen\textsuperscript{4}, Ziwei Hong\textsuperscript{5},\\
Junning Ding\textsuperscript{6}, Xinzhe Chai\textsuperscript{7}, Yu Ma\textsuperscript{3}, Jinghan Cao\textsuperscript{8}, Yuhang He\textsuperscript{9,$\dagger$}}
\IEEEauthorblockA{\textsuperscript{1}Columbia University\quad
\textsuperscript{2}University of Southern California\quad
\textsuperscript{3}Carnegie Mellon University\\
\textsuperscript{4}Northeastern University\quad
\textsuperscript{5}Lehigh University\quad
\textsuperscript{6}Ohio State University\\
\textsuperscript{7}Brown University\quad
\textsuperscript{8}San Francisco State University\quad
\textsuperscript{9}University of Virginia\\
United States}
\IEEEauthorblockA{\small
\begin{tabular}{@{}ll@{}}
Xinjin Li: \texttt{li.xinjin@columbia.edu} & Tianxin Zhou: \texttt{zhoutx0@gmail.com}\\
Yiliu Xu: \texttt{yiliux@alumni.cmu.edu} & Chengge Wen: \texttt{wen.cheng@northeastern.edu}\\
Ziwei Hong: \texttt{zxe1905@gmail.com} & Junning Ding: \texttt{junning.robin.ding@gmail.com}\\
Xinzhe Chai: \texttt{xinzhe\_chai@brown.edu} & Yu Ma: \texttt{yuma13926@gmail.com}\\
Jinghan Cao: \texttt{jcao3@alumni.sfsu.edu} & Yuhang He: \texttt{yuhang.he@outlook.com}
\end{tabular}}
\IEEEauthorblockA{\small Xinjin Li, Tianxin Zhou, and Yiliu Xu contributed equally to this work.\\
\textsuperscript{$\dagger$}Corresponding author: Yuhang He.}
}

\begin{document}
\maketitle

\begin{abstract}
Probabilistic traffic imputation requires modeling temporal and cross-sensor dependencies under incomplete observations. Contiguous sensor outages reduce local context and complicate the construction of informative conditions for diffusion models. We present \method, a boundary-scaffolded conditional diffusion model that combines an explicit representation of observed boundaries with original-signal generation. A fixed bidirectional scaffold provides a reference for missing entries without requiring a separately trained pre-imputer. The denoiser integrates structured state-space modeling with parallel temporal and sensor attention, and reverse diffusion reconstructs missing values while preserving observations. Experiments on PeMS08 show that \method achieves the lowest error in five of six test metric--pattern combinations, including all three block-missing metrics. Relative to CSDI, block-missing MAE, MSE, and CRPS decrease by 21.61\%, 47.59\%, and 22.51\%, respectively. Removing the scaffold or sensor attention increases block-validation MAE by 10.76\% or 42.19\%. These results demonstrate the effectiveness of combining explicit boundary conditioning with temporal and cross-sensor dependency modeling for probabilistic traffic reconstruction.
\end{abstract}


\section{Introduction}
Traffic-data imputation reconstructs unavailable sensor measurements from observed temporal and spatial dependencies. Recurrent, graph-based, and attention-based models exploit these dependencies to estimate missing values \cite{cao2018brits,cini2022grin,nie2024imputeformer}. Contiguous outages are particularly challenging: surrounding observations constrain the boundaries of a gap, while its internal trajectory depends on longer-range dynamics and measurements from related sensors.

Conditional diffusion models estimate a distribution over missing values rather than a single completion. CSDI learns this distribution from retained observations through self-supervised masking and temporal--feature attention \cite{tashiro2021csdi}. Several subsequent approaches enrich the conditional representation. PriSTI learns a prior from interpolated observations and geographic relations \cite{liu2023pristi}; RDPI generates residual corrections to an initial reconstruction \cite{liu2025rdpi}; and AdaSTI incorporates learned bidirectional state-space pre-imputation \cite{yang2025adasti}. These developments establish the importance of specifying both the conditioning information and the variable reconstructed by diffusion.

We developed \method (Scaffold-Conditioned Original-target Probabilistic Estimation) to combine explicit boundary conditioning with direct generation of missing signals. A fixed bidirectional scaffold averages the nearest retained observations around a gap, with one-sided and training-mean fallbacks when boundaries are unavailable. The denoiser integrates S4 temporal modeling \cite{gu2022s4} with parallel temporal and cross-sensor attention, followed by gated fusion. The scaffold supplies a consistent boundary reference; the learned denoiser reconstructs temporal variation and cross-sensor dependencies. Reverse diffusion operates in the original signal coordinates and preserves retained observations throughout sampling.

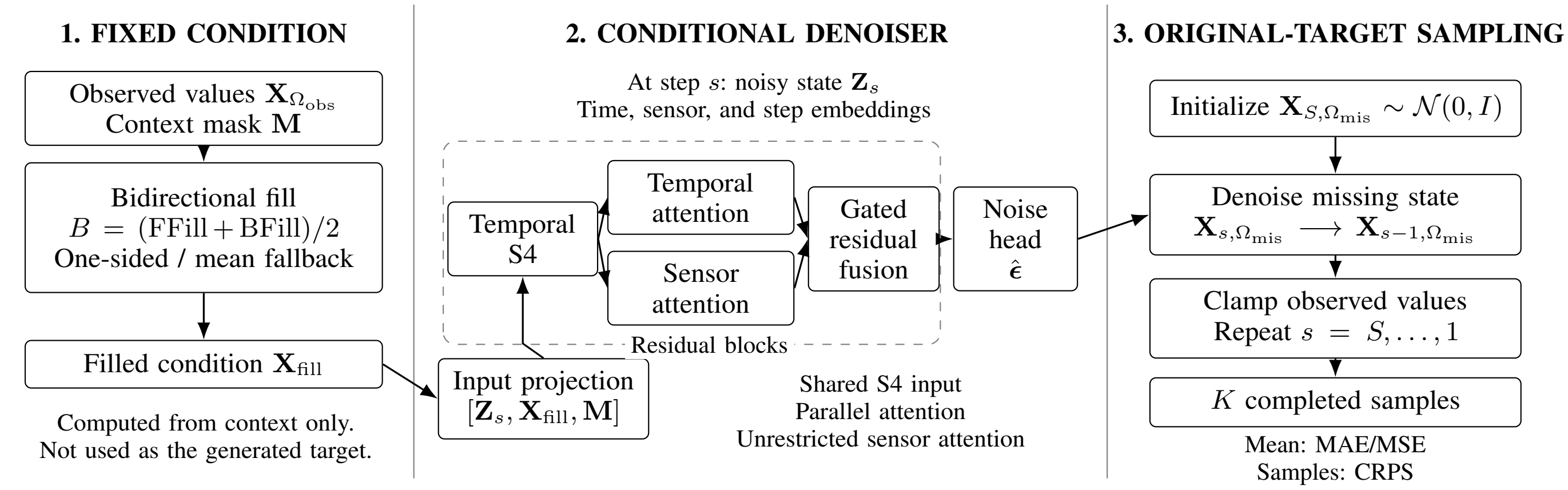
\begin{figure*}[t]
\centering
\begin{tikzpicture}[
 x=1cm,y=1cm,>=Latex,
 box/.style={draw,rounded corners=2pt,align=center,font=\small,inner sep=4pt},
 arr/.style={->,semithick},
 title/.style={font=\small\bfseries,align=center},
 note/.style={font=\footnotesize,align=center}
]
\path[use as bounding box] (0,-.1) rectangle (17.8,5.55);
\node[title] at (2.25,5.15) {1. FIXED CONDITION};
\node[title] at (8.65,5.15) {2. CONDITIONAL DENOISER};
\node[title] at (15.38,5.15) {3. ORIGINAL-TARGET SAMPLING};
\draw[gray] (4.68,.0)--(4.68,5.48);
\draw[gray] (12.7,.0)--(12.7,5.48);

\node[box,text width=3.85cm,minimum height=.65cm] (obs) at (2.25,4.28)
 {Observed values $\X_{\Oo}$\\Context mask $\M$};
\node[box,text width=3.85cm,minimum height=1.5cm] (scaf) at (2.25,2.90)
 {Bidirectional fill\\$B=(\FFill+\BFill)/2$\\One-sided / mean fallback};
\node[box,text width=3.85cm,minimum height=.55cm] (fill) at (2.25,1.32)
 {Filled condition $\X_{\mathrm{fill}}$};
\draw[arr] (obs)--(scaf);
\draw[arr] (scaf)--(fill);
\node[note,text width=4.2cm] at (2.25,.46)
 {Computed from context only.\\Not used as the generated target.};

\node[note,text width=7cm] at (8.62,4.40)
 {At step $s$: noisy state $\mathbf Z_s$\\Time, sensor, and step embeddings};
\node[box,text width=1.45cm,minimum height=.85cm] (s4) at (5.94,2.77)
 {Temporal\\S4};
\node[box,text width=1.87cm,minimum height=.85cm] (ta) at (8.00,3.25)
 {Temporal attention};
\node[box,text width=1.87cm,minimum height=.85cm] (sa) at (8.00,2.20)
 {Sensor attention};
\node[box,text width=1.23cm,minimum height=.95cm] (gate) at (10.00,2.77)
 {Gated\\residual\\fusion};
\node[box,text width=1.15cm,minimum height=.95cm] (head) at (11.64,2.77)
 {Noise\\head\\$\hat\eps$};
\node[box,text width=2.15cm,minimum height=.75cm] (proj) at (6.18,.92)
 {Input projection\\$[\mathbf Z_s,\X_{\mathrm{fill}},\M]$};
\draw[arr] (fill.east)--(proj.west);
\draw[arr] (proj.north)--(5.94,1.56)--(s4.south);
\draw[arr] (s4.east)--(ta.west);
\draw[arr] (s4.east)--(sa.west);
\draw[arr] (ta.east)--(gate.west);
\draw[arr] (sa.east)--(gate.west);
\draw[arr] (gate.east)--(head.west);
\draw[rounded corners=4pt,dashed,gray] (5.02,1.55) rectangle (10.77,3.90);
\node[note,fill=white,inner sep=2pt] at (8.10,1.55) {Residual blocks};
\node[note,text width=3.4cm] at (10.08,.78)
 {Shared S4 input\\Parallel attention\\Unrestricted sensor attention};

\node[box,text width=4.01cm,minimum height=.65cm] (init) at (15.34,4.28)
 {Initialize $\X_{S,\Om}\sim\mathcal N(0,I)$};
\node[box,text width=4.01cm,minimum height=.90cm] (rev) at (15.34,3.05)
 {Denoise missing state\\$\X_{s,\Om}\longrightarrow\X_{s-1,\Om}$};
\node[box,text width=4.01cm,minimum height=.80cm] (clamp) at (15.34,1.85)
 {Clamp observed values\\Repeat $s=S,\ldots,1$};
\node[box,text width=4.01cm,minimum height=.50cm] (out) at (15.34,.88)
 {$K$ completed samples};
\draw[arr] (init)--(rev);
\draw[arr] (head.east)--(rev.west);
\draw[arr] (rev)--(clamp);
\draw[arr] (clamp)--(out);
\node[note] at (15.34,.21) {Mean: MAE/MSE\\Samples: CRPS};
\end{tikzpicture}
\caption{Architecture of \method. Retained observations define a fixed bidirectional scaffold. The conditional denoiser applies S4 temporal modeling and parallel temporal--sensor attention with gated fusion. Reverse diffusion reconstructs missing values in the original signal coordinates while preserving retained observations.}
\label{fig:architecture}
\end{figure*}

Experiments on PeMS08 evaluated point and block missingness against statistical, neural, and generative baselines. \method achieved the lowest error in five of six metric--pattern combinations, including all block-missing metrics. The principal contributions are:
\begin{itemize}
\item A fixed bidirectional boundary representation that conditions original-signal diffusion without a separately trained pre-imputer.
\item An S4-enhanced denoiser with parallel temporal--sensor attention and gated fusion for joint temporal and cross-sensor reconstruction.
\item Experimental evidence of improved point-estimate and probabilistic reconstruction, supported by controlled component ablations.
\end{itemize}

\section{Related Work}
\subsection{Spatiotemporal Dependencies and Context}
DCRNN combines diffusion convolution with recurrent temporal modeling \cite{li2018dcrnn}, and ASTGCN integrates spatial and temporal attention with graph convolution \cite{guo2019astgcn}. For traffic control, Duan et al.'s BCT-APLight improves signal decisions through Bayesian policy refinement and attention-based adaptive pressure \cite{duan2025bayesian}. Temporal-context design also matters in other sequential tasks: Han et al.'s observation-window study provides design-aware evidence about context sufficiency in subscription churn prediction \cite{han2026earlyearlyenoughdesigndependent}.

For incomplete sensor observations, BRITS develops bidirectional recurrent reconstruction \cite{cao2018brits}, GRIN applies graph-neural message passing \cite{cini2022grin}, and ImputeFormer introduces low-rank attention for generalizable imputation \cite{nie2024imputeformer}. GSLI learns relationships at node and feature scales \cite{yang2025gsli}, while STAMImputer combines attention-based expert specialization with dynamically sampled graphs \cite{wang2025stam}. These imputation methods exploit temporal and cross-sensor information to reconstruct missing measurements.

\subsection{Conditional and Structured Representations}
The organization of available information is an explicit modeling choice. In fraud detection, Han et al.'s encoder study clarifies the benefits of interpretable and learned categorical representations \cite{han2026interpretablevslearnedencoders}. Zhang et al.'s BifrostRAG integrates entity and document graphs to strengthen multi-hop construction-safety question answering \cite{zhang2026bridging}. For heterogeneous temporal responses, Han and Xiao combine trajectory clustering and statistical analysis to characterize firm-level crisis patterns \cite{han2026decomposingfirmlevelcrisisresponses}. Li et al.'s Prompted Information Bottlenecks improve vision-model adaptation through task-relevant layer-wise information allocation \cite{li2026rethinking}. These contributions address structured representations in their respective domains.

In diffusion imputation, PriSTI derives a learned prior from interpolation and geographic information \cite{liu2023pristi}; RDPI refines initial estimates through residual diffusion \cite{liu2025rdpi}; and AdaSTI combines bidirectional S4 pre-imputation with adaptive conditional dependencies \cite{yang2025adasti}. \method instead combines a fixed endpoint-midpoint scaffold, original-signal diffusion, and an S4-enhanced parallel-attention denoiser. Its contribution is this joint specification of context, generated variable, and dependency modeling.

\subsection{Probabilistic Imputation and Conditional Diffusion}
GAIN establishes adversarial learning for imputation \cite{yoon2018gain}, with recurrent GAIN extending this formulation to sequential measurements \cite{cini2022grin}. DDPM provides the noise-prediction framework for iterative generation \cite{ho2020ddpm}, and CSDI adapts it to observation-conditioned time-series imputation \cite{tashiro2021csdi}. SSSD incorporates structured state-space representations into diffusion-based imputation and forecasting \cite{alcaraz2023sssd,gu2022s4}. Score-CDM develops score-weighted convolution and adaptive receptive fields \cite{zhang2024scorecdm}; SaSDim introduces adaptive noise scaling \cite{zhang2024sasdim}; MTSCI promotes consistency across masks and adjacent windows \cite{zhou2024mtsci}; FENCE supplies spatial--temporal feedback guidance \cite{mao2026fence}; and FastSTI accelerates sampling through pseudo-numerical diffusion \cite{cheng2024faststi}.

\subsection{Efficient Modeling and Component Evaluation}
Efficient sequence models retain informative context while reducing redundant computation or training data. Duan et al.'s ACL-LFT framework supports efficient multi-agent reasoning through adaptive context lengths and low-frequency representations \cite{duan2025adaptive}, while Li et al.'s DDTime preserves informative temporal structure through spectral alignment and information-bottleneck regularization \cite{li2025ddtime}. Complementarity among models is examined by Han and Wu's combinatorial fusion analysis, which identifies useful classifier combinations for fraud detection \cite{han2026validationstagecombinatorialfusionanalysis}.

For compact predictive models, Li et al.'s frequency-aligned distillation transfers multiscale dynamics to lightweight forecasters \cite{li2025frequency}, and Duan et al.'s MAVEN-T enables trajectory prediction through reinforced heterogeneous distillation \cite{duan2026maven}. Component-level analysis provides a separate way to explain model behavior: Han et al. combine factor attribution with ablation to characterize equity-return predictability \cite{han2026interpretablefactordecompositiondecision}. The present work evaluates its own conditioning and dependency modules through imputation-specific component ablations rather than treating evidence from these other tasks as traffic-imputation results.

\section{Method}
\subsection{Problem Formulation and Modeling Context}
Let $\X\in\R^{T\times N}$ denote a traffic window with $T$ time steps and $N$ sensors. A binary context mask $\M$ identifies retained observations:
\begin{equation}
\Oo=\{(t,n):M_{t,n}=1\},\quad
\Om=\{(t,n):M_{t,n}=0\}.
\label{eq:sets}
\end{equation}
The objective is to estimate $p_\theta(\X_{\Om}\mid\X_{\Oo},\M)$ while leaving $\X_{\Oo}$ unchanged. This is retrospective reconstruction: retained measurements preceding and following a gap belong to the available context. Diffusion operates on training-normalized values; original-signal coordinates refer to the signal itself rather than a residual relative to an initial estimate. Errors are evaluated after inverse normalization.

Point missingness retains local measurements around many individual targets, whereas a contiguous gap removes the intermediate observations needed to determine its shape. Endpoint values alone do not specify changes within that interval. \method therefore represents boundary levels explicitly and learns the remaining temporal and cross-sensor structure jointly. As shown in Fig.~\ref{fig:architecture}, a fixed scaffold $\mathbf B=f_{\mathrm{bi}}(\X_{\Oo},\M;\boldsymbol\mu)$ is separated from the evolving diffusion state, where $\boldsymbol\mu$ contains training-set sensor means. Because the scaffold is a function of retained observations and fixed training statistics, it reorganizes available evidence rather than adding measurements. The mask distinguishes measured entries from constructed references even when their numerical values coincide.

This distinction is important for structured outages. Within a gap, the mask and time embeddings identify the locations requiring reconstruction, the scaffold supplies the neighboring measurement level, and the sensor representation provides context from other locations. These roles remain separate in the network input. A missing entry with a mean-valued fallback is consequently not treated as an observed average measurement, and the fallback does not remove that entry from the reconstruction target.

\subsection{Bidirectional Boundary Conditioning}
For a missing position $(t,n)$, define the nearest retained temporal indices
\begin{align}
\tau^-_{t,n}&=\max\{u<t:M_{u,n}=1\},\nonumber\\
\tau^+_{t,n}&=\min\{u>t:M_{u,n}=1\}.
\label{eq:neighbors}
\end{align}
Let $a^-_{t,n}$ and $a^+_{t,n}$ indicate whether these sets are nonempty. Forward and backward filling give $\FFill_{t,n}=X_{\tau^-_{t,n},n}$ and $\BFill_{t,n}=X_{\tau^+_{t,n},n}$ whenever the corresponding observation exists. The scaffold is
\begin{equation}
B_{t,n}=\begin{cases}
(\FFill_{t,n}+\BFill_{t,n})/2,&a^-_{t,n}=a^+_{t,n}=1,\\
\FFill_{t,n},&a^-_{t,n}=1,\ a^+_{t,n}=0,\\
\BFill_{t,n},&a^-_{t,n}=0,\ a^+_{t,n}=1,\\
\mu_n,&a^-_{t,n}=a^+_{t,n}=0.
\end{cases}
\label{eq:scaffold}
\end{equation}
Here $\mu_n$ is the training mean in normalized coordinates. The complete conditional input preserves observations:
\begin{equation}
\X_{\mathrm{fill}}=\M\odot\X+(1-\M)\odot\mathbf B.
\label{eq:filled}
\end{equation}
Only missing entries use $\mathbf B$; its values on $\Oo$ are immaterial to Eq.~\eqref{eq:filled}. Artificial training targets are removed before both directional passes, so neither endpoint search uses their values.

Every position in a gap with the same observed endpoints receives the same midpoint reference, rather than a distance-weighted linear trajectory. The scaffold thus specifies a boundary level without prescribing the generated trajectory. One-sided filling handles window-edge gaps, while the mean fallback defines a valid input when an entire sensor window is unobserved. Temporal and sensor embeddings preserve position identity despite repeated scaffold values. Two directional passes construct the condition in $O(TN)$ operations; this condition is reused across diffusion steps and samples.

\subsection{Original-Signal Conditional Diffusion}
Let $s\in\{1,\ldots,S\}$ index diffusion steps, with $\alpha_s=1-\beta_s$ and $\bar\alpha_s=\prod_{i=1}^s\alpha_i$. Following conditional missing-signal diffusion \cite{tashiro2021csdi}, the forward process is
\begin{equation}
\X_{s,\Om}=\sqrt{\bar\alpha_s}\X_{0,\Om}
+\sqrt{1-\bar\alpha_s}\eps_{\Om},
\label{eq:forward}
\end{equation}
where $\eps\sim\mathcal N(0,I)$ and $\X_0$ denotes the clean signal. The full-window denoiser input combines exact retained observations and noisy missing values:
\begin{equation}
\mathbf Z_s=\M\odot\X+(1-\M)\odot\X_s.
\label{eq:clamp}
\end{equation}
The model predicts $\hat\eps=\eps_\theta(\mathbf Z_s,s\mid\X_{\mathrm{fill}},\M)$. The DDPM parameterization \cite{ho2020ddpm} gives the reverse mean
\begin{equation}
\boldsymbol\mu_{\theta,\Om}=\frac{1}{\sqrt{\alpha_s}}
\left(\X_{s,\Om}-\frac{\beta_s}{\sqrt{1-\bar\alpha_s}}\hat\eps_{\Om}\right).
\label{eq:reverse}
\end{equation}
The next missing state is drawn from $\mathcal N(\boldsymbol\mu_{\theta,\Om},\sigma_s^2 I)$, with scheduled reverse variance $\sigma_s^2$. Equation~\eqref{eq:clamp} reinserts retained observations after every update. Thus, observation consistency is enforced by the sampling procedure, rather than entrusted to a learned reconstruction loss.

Writing $\mathcal C=(\X_{\Oo},\M,\X_{\mathrm{fill}})$, the reverse generator factorizes as
\begin{equation}
\begin{split}
p_\theta(\X_{0:S,\Om}\mid\mathcal C)
={}&p(\X_{S,\Om})\\
&\cdot\prod_{s=1}^{S}p_\theta(\X_{s-1,\Om}\mid\X_{s,\Om},\mathcal C),
\end{split}
\label{eq:reversejoint}
\end{equation}
with a standard Gaussian initial distribution. Marginalizing the intermediate states yields the predictive distribution of the missing signal. Although each transition uses a diagonal covariance, its mean depends on the full conditioned window through the denoiser. The resulting samples therefore represent coupled reconstructions across time and sensors, rather than independent estimates at individual missing cells. The fixed condition is shared by all transitions, while their means change with the step embedding and evolving noisy state.

The same noise estimate implies a clean-signal prediction
\begin{equation}
\widehat{\X}_{0,\Om}=\frac{\X_{s,\Om}-\sqrt{1-\bar\alpha_s}\hat\eps_{\Om}}{\sqrt{\bar\alpha_s}}.
\label{eq:cleanestimate}
\end{equation}
This expression makes the generated coordinates explicit. Residual diffusion instead defines $\mathbf R_0=\X_{0,\Om}-\mathbf B_{\Om}$. Under the same forward noise, its state satisfies $\mathbf R_s=\X_{s,\Om}-\sqrt{\bar\alpha_s}\mathbf B_{\Om}$. \method uses $\X_s$ directly and supplies the scaffold through conditioning; no scaffold is added to the generated output. The missing trajectory is therefore not constrained to equal the midpoint reference or remain between its endpoints.

\subsection{S4-Enhanced Temporal--Sensor Denoiser}
\textbf{Input representation.}
The noisy state, filled condition, and context mask are concatenated along the feature dimension and projected to a shared representation:
\begin{equation}
\begin{split}
\mathbf H_0={}&\phi([\mathbf Z_s,\X_{\mathrm{fill}},\M])
+P_t\mathbf E^{\mathrm{time}}\\
&+P_n\mathbf E^{\mathrm{sensor}}+P_s\mathbf E_s^{\mathrm{step}},
\end{split}
\label{eq:input}
\end{equation}
where $\mathbf H_0\in\R^{T\times N\times d}$. Temporal embeddings are broadcast over sensors, sensor embeddings over time, and the diffusion-step embedding over both axes. The projections align their hidden dimensions. These inputs distinguish observation status, location, and noise level while exposing the same fixed reference at every denoising step.

\textbf{Structured temporal encoding.}
Each residual block applies S4 along time independently for each sensor \cite{gu2022s4}. Its underlying discretized state-space operator has the form
\begin{equation}
\mathbf h_t=\overline{\mathbf A}\mathbf h_{t-1}+\overline{\mathbf B}\mathbf u_t,
\qquad \mathbf y_t=\mathbf C\mathbf h_t+\mathbf D\mathbf u_t,
\label{eq:ssm}
\end{equation}
where $\mathbf u_t$ is a temporal input, $\mathbf h_t$ is a dynamical state, and $\mathbf y_t$ is its output. The structured transition summarizes dependencies across successive time positions. These state-space quantities are distinct from the scaffold $\mathbf B$.

Unrolling the recurrence gives
\begin{equation}
\begin{split}
\mathbf y_t={}&\mathbf C\overline{\mathbf A}^{\,t}\mathbf h_0+\mathbf D\mathbf u_t\\
&+\sum_{u=1}^{t}\mathbf C\overline{\mathbf A}^{\,t-u}\overline{\mathbf B}\mathbf u_u.
\end{split}
\label{eq:stateunroll}
\end{equation}
The transition powers encode temporal influences at different lags, providing a structured basis for aggregating information beyond immediately adjacent measurements. This temporal operator complements attention: the state-space representation encodes sequential evolution, whereas attention subsequently selects context-dependent relationships among its outputs. The block forms
\begin{equation}
\widetilde{\mathbf H}_r=\mathbf H_r+\Sfour(\mathbf H_r),
\label{eq:s4res}
\end{equation}
so the original hidden representation remains available alongside the temporally encoded features.

\textbf{Parallel temporal and sensor attention.}
Both attention branches receive $\widetilde{\mathbf H}_r$:
\begin{align}
\mathbf H_r^{\mathrm{time}}&=\Attn_T(\widetilde{\mathbf H}_r),\nonumber\\
\mathbf H_r^{\mathrm{sensor}}&=\Attn_N(\widetilde{\mathbf H}_r).
\label{eq:branches}
\end{align}
For a temporal head, the input slice contains the $T$ positions of one sensor; for a sensor head, it contains the $N$ sensors at one time. With branch-specific projections $Q=HW_Q$, $K=HW_K$, and $V=HW_V$, each head computes
\begin{equation}
\Attn(Q,K,V)=\operatorname{softmax}
\left(\frac{QK^\top}{\sqrt{d_k}}\right)V.
\label{eq:attn}
\end{equation}
Temporal attention selects informative positions within a sensor window. Sensor attention aggregates related measurements without a predefined geographic adjacency restriction. Since each sensor token already includes S4-derived temporal information, this branch combines temporally contextualized sensor states, not only simultaneous raw measurements. The two branches operate in parallel rather than applying one branch to the other's output.

This ordering preserves the same temporally enriched input for both dependency models. Temporal attention relates positions within each sequence, including retained context on either side of an outage; sensor attention relates locations whose temporal states provide relevant reconstruction evidence. Repeated residual blocks propagate these interactions through the shared tensor. Consequently, cross-sensor evidence at a given denoising stage can affect subsequent temporal representations without requiring an explicit road-network adjacency matrix.

\textbf{Gated fusion and noise prediction.}
The temporal branch controls a sigmoid gate and the sensor branch supplies a bounded feature transformation:
\begin{align}
\mathbf U_r&=\sigma(W_t\mathbf H_r^{\mathrm{time}})\odot
\tanh(W_f\mathbf H_r^{\mathrm{sensor}}),\nonumber\\
\mathbf H_{r+1}&=\mathbf H_r+W_o\mathbf U_r.
\label{eq:fusion}
\end{align}
The linear maps act on the hidden feature dimension. Elementwise gating modulates cross-sensor features according to temporal context, while the residual path preserves the incoming representation. Stacked blocks refine these interactions, and the output head maps the final tensor to a noise estimate at every time--sensor position. Attention and gate values vary with the noisy state even though the scaffold is fixed. At fixed hidden width, axis-wise attention requires $O(NT^2+TN^2)$ score computation per block, compared with $O(T^2N^2)$ for attention over all time--sensor pairs jointly.

\subsection{Training and Probabilistic Reconstruction}
We trained \method by partitioning available measurements into retained context and artificially hidden targets. Let $\mathbf A$ denote the original availability mask and $\mathbf Q$ the target mask, so $\mathbf A=\M+\mathbf Q$ and $\M\odot\mathbf Q=0$. Naturally unavailable entries are excluded from both supervised sets. The target loss is
\begin{equation}
\mathcal L_{\mathrm{mis}}=\mathbb E\left[
\frac{\|\mathbf Q\odot(\hat\eps-\eps)\|_2^2}{\sum_{t,n}Q_{t,n}}\right].
\label{eq:lossmis}
\end{equation}
The expectation covers training windows, target masks, diffusion steps, and Gaussian perturbations. Clean target values enter forward corruption and loss evaluation, but not the scaffold or retained-observation channels. This separates supervision from conditioning information.

During training, Eq.~\eqref{eq:forward} supplies supervised noisy states at the artificial targets, where clean measurements are available. Naturally missing measurements do not provide regression targets. The target and context losses are normalized over their respective masks, so their aggregation is expressed per participating entry rather than as an unnormalized sum over the window. The scaffold construction rule is the same in training and inference; only the set of retained measurements changes.

An auxiliary term regularizes observed-position predictions:
\begin{align}
\mathcal L_{\mathrm{obs}}&=\mathbb E\left[
\frac{\|\M\odot(\hat\eps-\eps)\|_2^2}{|\Oo|}\right],\nonumber\\
\mathcal L&=\mathcal L_{\mathrm{mis}}+\lambda\mathcal L_{\mathrm{obs}}.
\label{eq:loss}
\end{align}
Because observed inputs remain clamped, their sampled noise is independent of the denoiser input. Its zero mean eliminates the expected cross term, leaving a squared penalty on observed-position noise predictions plus an additive constant. The auxiliary term therefore encourages zero output on retained entries, while Eq.~\eqref{eq:lossmis} trains reconstruction at hidden targets.

At inference, the scaffold was constructed once per window and reused throughout reverse diffusion. Independent Gaussian initial states yielded $K$ completed samples, each satisfying exact observation preservation. Table~\ref{tab:algorithm} summarizes the procedure. Their mean $\overline{\X}=K^{-1}\sum_{k=1}^{K}\widehat{\X}^{(k)}$ provided the point prediction, while the sample set defined the empirical predictive distribution. These are complementary summaries of the same conditional generator, not outputs of separately trained point and probabilistic models.

Observation preservation also holds after averaging, because every sample contains the same retained measurements. Variation across samples is confined to reconstructed entries and reflects the generator's conditional sampling distribution. The empirical marginal at each held-out position is used for probabilistic scoring, while each complete sample retains the temporal--sensor structure imposed jointly by the denoiser.

\begin{table}[t]
\centering
\caption{Sampling with a fixed scaffold and original-signal targets.}
\label{tab:algorithm}
\small\setlength{\tabcolsep}{3pt}
\begin{tabularx}{\columnwidth}{cY}
\toprule
Step & Operation\\
\midrule
1 & Construct $\X_{\mathrm{fill}}$ from retained observations using Eqs.~\eqref{eq:scaffold}--\eqref{eq:filled}; keep it fixed.\\
2 & Draw an independent Gaussian initial state $\X_{S,\Om}$ for the missing positions.\\
3 & For $s=S,\ldots,1$, predict noise from the current state, scaffold, mask, and embeddings.\\
4 & Update the original missing state using Eq.~\eqref{eq:reverse}, and reinsert exact retained observations.\\
5 & Repeat for $K$ samples; use their mean for MAE/MSE and their empirical distribution for CRPS.\\
\bottomrule
\end{tabularx}
\end{table}

\section{Experiments}
\subsection{Experimental Setup}
We evaluated traffic-flow imputation on PeMS08, using the dataset release associated with ASTGCN \cite{guo2019astgcn}. The data were divided chronologically into training, validation, and test sets in a 7:1:2 ratio. Normalization used training data only. Point missingness removed individual observations, while block missingness combined contiguous outages with background point masking. All methods used the same data splits and evaluation masks.

MAE and MSE assessed point-reconstruction accuracy, and the continuous ranked probability score (CRPS) assessed predictive distributions \cite{gneiting2007strictly}. Metrics were computed on hidden evaluation entries after inverse normalization. We compared \method with linear interpolation, vector autoregression (VAR), BRITS \cite{cao2018brits}, GRIN \cite{cini2022grin}, ImputeFormer \cite{nie2024imputeformer}, recurrent GAIN (rGAIN) \cite{cini2022grin,yoon2018gain}, CSDI \cite{tashiro2021csdi}, and PriSTI \cite{liu2023pristi}.

\begin{table*}[t]
\centering
\caption{PeMS08 test results. Lower values indicate better performance; bold denotes the lowest error in each column. Subscripts denote standard deviations across repeated inference.}
\label{tab:main}
\small\setlength{\tabcolsep}{4.0pt}
\begin{tabular}{lrrrrrr}
\toprule
& \multicolumn{3}{c}{Point missing} & \multicolumn{3}{c}{Block missing}\\
\cmidrule(lr){2-4}\cmidrule(lr){5-7}
Method & MAE & MSE & CRPS & MAE & MSE & CRPS\\
\midrule
SCOPE (ours) & $\rstd{9.8694}{0.0010}$ & $\rstd{\mathbf{280.3752}}{0.5689}$ & $\rstd{\mathbf{7.1544}}{0.0013}$ & $\rstd{\mathbf{11.2340}}{0.0138}$ & $\rstd{\mathbf{385.0558}}{1.2024}$ & $\rstd{\mathbf{8.1118}}{0.0057}$\\
PriSTI & $\rstd{10.9893}{0.0105}$ & $\rstd{314.4986}{0.6018}$ & $\rstd{7.8929}{0.0073}$ & $\rstd{12.8901}{0.0160}$ & $\rstd{503.5791}{1.5141}$ & $\rstd{9.2751}{0.0136}$\\
CSDI & $\rstd{11.6724}{0.0133}$ & $\rstd{417.7938}{1.7786}$ & $\rstd{8.5309}{0.0118}$ & $\rstd{14.3315}{0.0213}$ & $\rstd{734.6761}{3.0166}$ & $\rstd{10.4681}{0.0172}$\\
ImputeFormer & $\dstd{\mathbf{9.6295}}$ & $\dstd{293.6799}$ & $\dstd{9.6295}$ & $\dstd{12.2709}$ & $\dstd{453.9510}$ & $\dstd{12.2709}$\\
GRIN & $\dstd{12.3655}$ & $\dstd{411.3362}$ & $\dstd{12.3655}$ & $\dstd{16.3934}$ & $\dstd{873.7947}$ & $\dstd{16.3934}$\\
Linear interpolation & $\dstd{13.7497}$ & $\dstd{511.8821}$ & $\dstd{13.7497}$ & $\dstd{31.7456}$ & $\dstd{3353.3297}$ & $\dstd{31.7456}$\\
VAR & $\dstd{18.4844}$ & $\dstd{1187.3993}$ & $\dstd{18.4844}$ & $\dstd{26.2322}$ & $\dstd{2596.8962}$ & $\dstd{26.2322}$\\
BRITS & $\dstd{16.9324}$ & $\dstd{879.8068}$ & $\dstd{16.9324}$ & $\dstd{22.0077}$ & $\dstd{1627.2322}$ & $\dstd{22.0077}$\\
rGAIN & $\rstd{19.1117}{0.0247}$ & $\rstd{1081.4106}{2.2726}$ & $\rstd{14.1100}{0.0130}$ & $\rstd{25.0588}{0.0787}$ & $\rstd{2214.6770}{6.7941}$ & $\rstd{18.5316}{0.0266}$\\
\bottomrule
\end{tabular}
\par\vspace{2pt}\begin{minipage}{0.99\textwidth}\footnotesize
MAE and CRPS are reported in traffic-flow units; MSE is reported in squared units.
\end{minipage}
\end{table*}

\subsection{Test Results}
Table~\ref{tab:main} reports test performance under point and block missingness. \method achieves the lowest error in five of six metric--pattern combinations, including all three block-missing metrics. ImputeFormer obtains the lowest point-missing MAE, while \method obtains the lowest MSE and CRPS in both settings.

\textbf{Comparison with diffusion baselines.}
Relative to CSDI, \method reduces point-missing MAE from 11.6724 to 9.8694 and block-missing MAE from 14.3315 to 11.2340, corresponding to reductions of 15.45\% and 21.61\%. MSE decreases by 32.89\% and 47.59\%, respectively. CRPS decreases from 8.5309 to 7.1544 under point missingness and from 10.4681 to 8.1118 under block missingness. These results show improvements in both point reconstruction and distributional scoring, with larger relative reductions under the evaluated block-missing protocol.

PriSTI provides a comparison with learned interpolation-based conditioning. \method reduces its point-missing MAE from 10.9893 to 9.8694 and block-missing MAE from 12.8901 to 11.2340, reductions of 10.19\% and 12.85\%. Under block missingness, MSE decreases from 503.5791 to 385.0558 and CRPS from 9.2751 to 8.1118. The fixed-scaffold model therefore improves on this learned-prior baseline across all reported metrics. Section~\ref{sec:ablation} evaluates the contribution of the scaffold within the \method architecture.

\textbf{Comparison with point-estimate methods.}
ImputeFormer achieves a lower point-missing MAE than \method, 9.6295 versus 9.8694. However, \method achieves a lower MSE in the same setting, 280.3752 versus 293.6799. Under block missingness, \method improves both MAE and MSE, from 12.2709 to 11.2340 and from 453.9510 to 385.0558, respectively. Thus, the improvement over ImputeFormer is metric-dependent for isolated missing entries and consistent across point-error metrics for contiguous outages.

Linear interpolation has a block-missing MAE of 31.7456, compared with 11.2340 for \method. The comparison distinguishes direct interpolation from the use of boundary values as context for a learned spatiotemporal reconstruction. The latter combines those values with temporal representations and measurements from other sensors. Across the evaluated baselines, \method provides the strongest block-missing results without requiring a separately trained conditional pre-imputer.

\textbf{Sensitivity to the missingness pattern.}
Across the two reported settings, \method's MAE increased from 9.8694 to 11.2340, whereas CSDI increased from 11.6724 to 14.3315 and ImputeFormer from 9.6295 to 12.2709. This comparison shows a smaller deterioration for \method under the evaluated block configuration. The joint MAE and MSE reductions indicate improvements in both absolute and squared reconstruction error; the lower MSE gives additional weight to reductions in larger errors. The point-missing comparison also demonstrates why the metrics are complementary: ImputeFormer led MAE, whereas \method led MSE and CRPS. The component analysis below examines the architectural contributions associated with the block-missing advantage.

\subsection{Component Ablations}
\label{sec:ablation}
\begin{table}[t]
\centering
\caption{Component ablations on the block-missing validation set. $\Delta$ denotes the relative MAE increase over the full model.}
\label{tab:ablation}
\small\setlength{\tabcolsep}{4.5pt}
\begin{tabular}{lrr}
\toprule
Variant & MAE & $\Delta$\\
\midrule
Full & $\rstd{\mathbf{11.9209}}{0.0242}$ & $0.00\%$\\
No scaffold & $\rstd{13.2041}{0.0183}$ & $+10.76\%$\\
Forward-only scaffold & $\rstd{12.6088}{0.0176}$ & $+5.77\%$\\
No S4 & $\rstd{12.6974}{0.0360}$ & $+6.51\%$\\
No sensor attention & $\rstd{16.9498}{0.0402}$ & $+42.19\%$\\
\bottomrule
\end{tabular}
\par\vspace{2pt}\begin{minipage}{\columnwidth}\footnotesize
Subscripts denote standard deviations across repeated inference. Relative changes are computed from the displayed MAE values.
\end{minipage}
\end{table}

Table~\ref{tab:ablation} reports component ablations on the block-missing validation set. Each variant changes the indicated component while retaining the common training and evaluation protocol. The full model has a validation MAE of 11.9209. These validation results are distinct from the test results in Table~\ref{tab:main}.

\textbf{Boundary conditioning.}
Removing the scaffold increases MAE to 13.2041, a 10.76\% increase. The variant retains observed values, the mask, S4, and both attention branches, so the comparison measures the contribution of explicit boundary conditioning within the same denoising architecture. The variant is not equivalent to CSDI, because it retains the \method denoiser. Replacing the bidirectional scaffold with a forward-only scaffold increases MAE to 12.6088, or 5.77\%. This result demonstrates the benefit of using observations on both sides of a gap for retrospective imputation.

\textbf{Temporal and cross-sensor modeling.}
Removing S4 increases MAE to 12.6974, or 6.51\%, despite retaining both attention branches. Removing sensor attention produces the largest increase, to 16.9498, or 42.19\%, while retaining S4 and temporal attention. The ablations establish that the state-space layer and cross-sensor branch each contribute to reconstruction accuracy in the evaluated configuration. In particular, the sensor-attention result demonstrates the importance of cross-sensor information when contiguous missingness reduces local observations.

These comparisons distinguish representation from information availability. The no-scaffold variant still received the retained observations; its higher error supports explicitly organizing their boundary information. Likewise, removing S4 left temporal attention available, so its degradation identifies a contribution beyond attention alone. Removing sensor attention left both within-sensor mechanisms intact, yet produced the largest increase. The results thus support combining temporal dynamics with cross-sensor evidence rather than treating either as sufficient. Each result is a component-removal comparison within a jointly trained model; the percentage changes are not additive estimates of independent effects.

\section{Conclusion}
This paper presented \method, a conditional diffusion model that couples explicit boundary representations with learned spatiotemporal dependencies for probabilistic traffic imputation. Its bidirectional scaffold is constructed from retained observations and remains fixed throughout denoising. Original-signal diffusion uses this reference as context without a separately trained pre-imputation network or an output defined by residual correction. The S4-enhanced denoiser integrates temporal dynamics with parallel temporal and sensor attention, and gated fusion combines their complementary representations.

On PeMS08, \method achieved the lowest error in five of six test metric--pattern combinations and led all three block-missing metrics. Relative to CSDI, block MAE, MSE, and CRPS decreased by 21.61\%, 47.59\%, and 22.51\%; the corresponding improvements over PriSTI were 12.85\%, 23.54\%, and 12.54\%. ImputeFormer retained the lowest point-missing MAE, while \method obtained lower MSE and CRPS in that setting. The strongest advantage therefore concerned contiguous reconstruction, alongside competitive isolated-entry imputation.

Component ablations connected these gains to the design: boundary conditioning and bidirectionality improved reconstruction, S4 contributed beyond attention, and removing sensor attention caused the largest degradation. Together, these findings support a separation between explicit context construction and learned conditional generation. A fixed reference represents available boundaries consistently, while the temporal--sensor denoiser reconstructs the missing dynamics and their predictive distribution.

\bibliographystyle{IEEEtran}
\bibliography{references}
\end{document}